\documentclass[letterpaper]{article} % DO NOT CHANGE THIS
\usepackage{aaai2027}  % DO NOT CHANGE THIS
\usepackage[hyphens]{url}  % DO NOT CHANGE THIS
\usepackage{graphicx} % DO NOT CHANGE THIS
\usepackage{natbib}  % DO NOT CHANGE THIS AND DO NOT ADD ANY OPTIONS TO IT
\usepackage{caption} % DO NOT CHANGE THIS AND DO NOT ADD ANY OPTIONS TO IT
\usepackage{algorithm}
\usepackage{algorithmic}
\usepackage{amsmath}
\usepackage{amssymb}
\usepackage{booktabs}

\usepackage{newfloat}
\usepackage{listings}
\DeclareCaptionStyle{ruled}{labelfont=normalfont,labelsep=colon,strut=off} % DO NOT CHANGE THIS
\floatstyle{ruled}
\newfloat{listing}{tb}{lst}{}
\floatname{listing}{Listing}

\usepackage{booktabs}

\title{CR-VLA: Compression-Robust Vision-Language-Action Models for Remote Deployment}
\author{
    Chang Wu\textsuperscript{\rm 1}, Yuqi Zhu\textsuperscript{\rm 1}\corresponding, Gang He\textsuperscript{\rm 1}\corresponding, Jiahao Shi\textsuperscript{\rm 1},\\
    Guancheng Quan\textsuperscript{\rm 1}, Kepeng Xu\textsuperscript{\rm 1,2}\corresponding, Weiran Wang\textsuperscript{\rm 1}
}
\affiliations{
    \textsuperscript{\rm 1}Xidian University\\
    \textsuperscript{\rm 2}China Electronics Standardization Institute\\
}

\begin{document}

\maketitle

\begin{abstract}
Under limited bandwidth, remotely deployed Vision-Language-Action (VLA) models often require visual compression to meet runtime frequency demands, which inevitably degrades perception and manipulation performance. To address this issue, we propose a Compression-Robust VLA (CR-VLA) for remote deployment, enabling fast adaptation to varying compression levels while preserving task performance. Specifically, we design a two-stage compression adapter, consisting of Compression Prior Extraction (CPE) and Compression-Aware Modulation (CAM). CPE employs a pretrained compression-adaptive extractor to derive a compact compression prior from compressed inputs and aligns it with the scale of the vision tokens. CAM uses these priors to refine visual tokens. During training, an auxiliary head aligns intermediate VLM features with their clean counterparts, efficiently improves the model's perception and understanding under compression. To enhance manipulation robustness, the compression prior is further injected into the action expert to guide correct action generation. Extensive experiments in both simulation and real-world settings demonstrate that CR-VLA maintains robust performance across varying compression levels while requiring substantially fewer task-specific training iterations.
\end{abstract}


\begin{figure}[t!]
\centering
\includegraphics[width=0.38\textwidth]{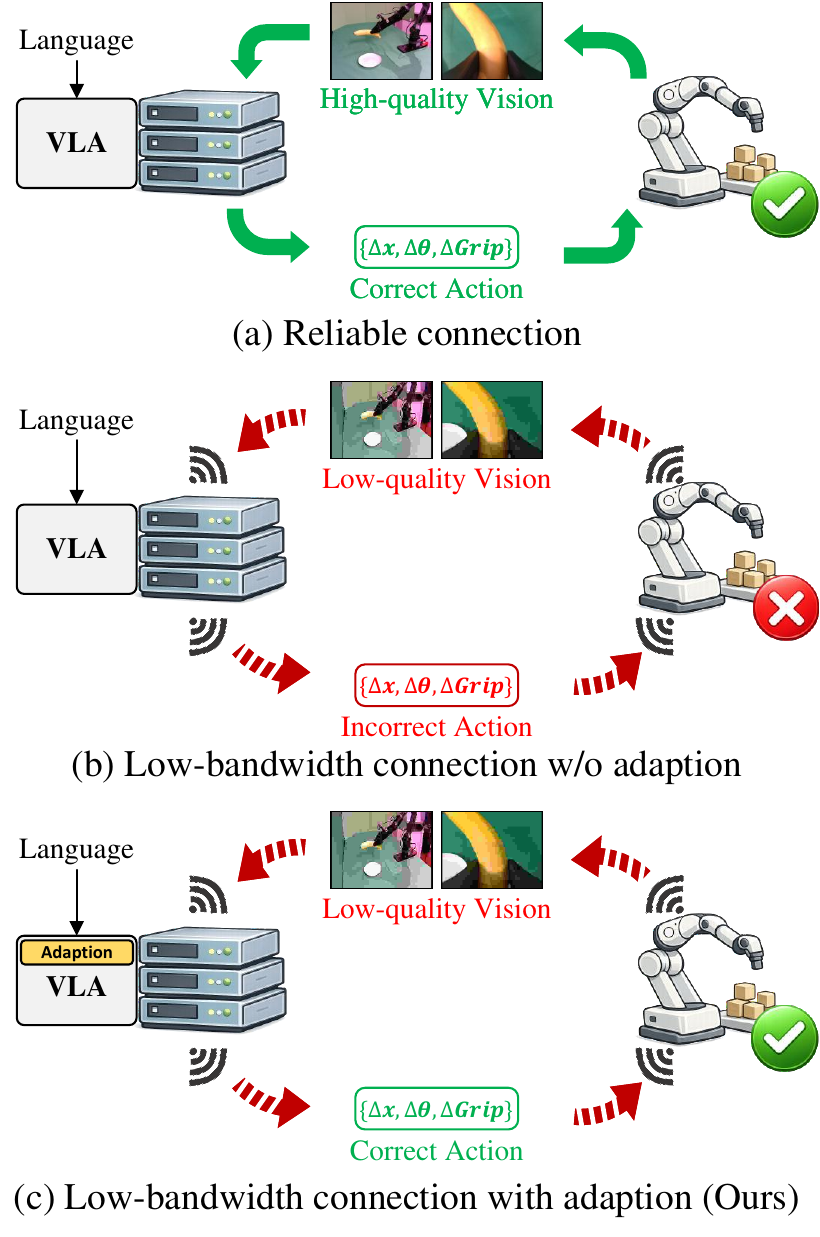}
\vspace{-10pt}
\caption{(a) Normal closed-loop robotic inference under reliable connections. (b) In low-bandwidth scenarios, degraded image quality leads to action prediction failure, resulting in task failure. (c) With the proposed adaptation method, high-quality task execution can still be maintained under degraded visual inputs.}
\label{figure1}
\vspace{-15pt}
\end{figure}

\section{Introduction}

Robotic manipulation relies on the integration of vision-language reasoning and precise action control in the three-dimensional physical world. Vision-language-action (VLA) models \cite{vla9rt2,vla10pi0.5,vla11openvlaoft} have recently gained significant attention for their impressive accuracy and strong instruction-following abilities in robotic manipulation tasks. However, recent VLA models \cite{3d1paligemma,3d23dcavla,3d3geovla,3d4pointvla,3d5evo0} rely heavily on high-fidelity and large-scale data transmission, imposing significant bandwidth demands during real-world deployment.

As shown in Fig. \ref{figure1}, these issues are primarily attributed to three challenging factors in real-world robotic manipulation: (1) Constrained communication resources. In industrial scenarios, multiple agents are often required to share constrained network bandwidth which is typically limited and unstable. Empirical studies \cite{rvs} demonstrate that images must be compressed to only 0.1\% of their original size to satisfy the channel transmission constraints. (2) In industrial scenarios, cameras are often physically decoupled from computing units, while low-latency inference and control demand minimal transmission delays, posing significant deployment challenges. (3) Divergence between compression optimization objectives and that of conventional approaches like video coding for machines (VCM). Image fidelity and recognition accuracy alone do not establish whether a compressed observation retains the cues needed for closed-loop manipulation \cite{rvs}. 
Therefore, enabling models to adaptively handle degraded visual inputs and network fluctuations under low-bandwidth conditions has become a critical challenge for industrial deployment.

% \begin{figure*}[t!]
% \centering
% \includegraphics[width=1.0\linewidth]{figs/line_chart (4).pdf}
% \vspace{-20pt}
% \caption{Visualization of compression quality in simulation environment and the impact of image degradation on VLA model success rates.}
% \label{previous research}
% \vspace{-10pt}
% \end{figure*}

\begin{figure}[t]
\centering
\includegraphics[width=0.37\textwidth]{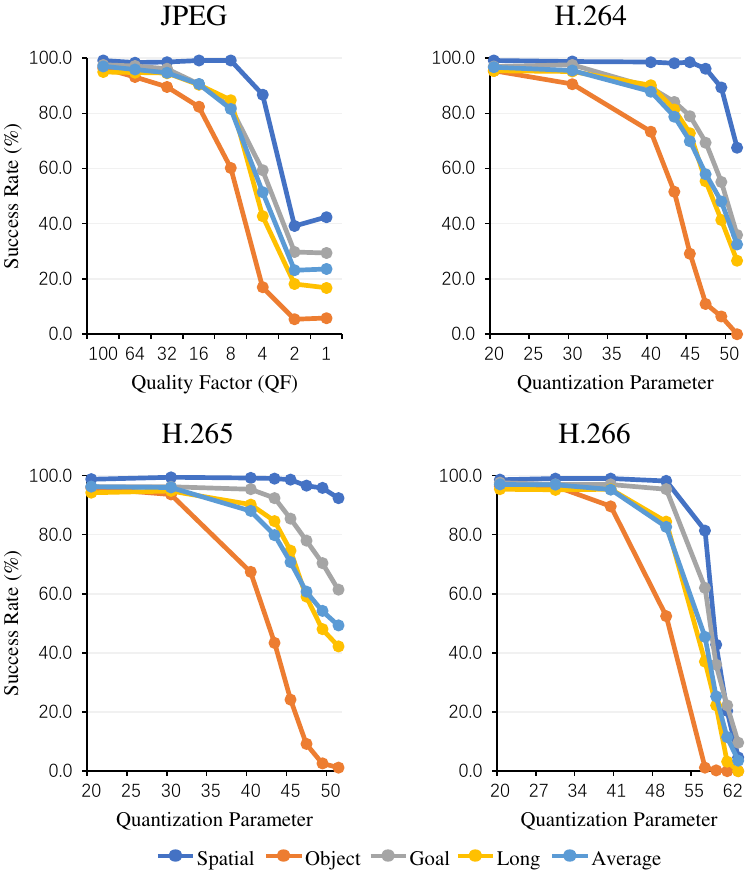}
\caption{Visualization of compression quality in simulation environment and the impact of image degradation on VLA model success rates.}
\label{previous research}
\vspace{-15pt}
\end{figure}

To analyze this, we conduct a lightweight preliminary study: To simulate visual transmission under diverse bandwidth constraints, we employ various compression methods with different compression ratios to a mainstream VLA model \cite{vla17vlaadapter} in the LIBERO simulation environment \cite{libero}. 
% As shown in Fig. \ref{previous research}, results show that all four compression methods exhibit a cliff-like drop in task success rates across the four LIBERO suites, demonstrating the severe performance degradation of VLA models under low-bandwidth conditions. Notably, the high degradation thresholds observed in the Object and Long tasks indicate that object-centric and complex tasks are most affected by visual compression.
As shown in Fig. \ref{previous research}, we evaluate VLA-Adapter on four LIBERO suites using JPEG, H.264, H.265, and H.266. Task success falls under severe compression, with the size of the drop varying across suites and codecs. These results motivate us to examine how compression affects visual encoding, intermediate VLM representations, and action prediction. We find that compression artifacts can distort task-relevant visual features and shift VLM representations, making action predictions less reliable when image quality fluctuates during remote deployment.

% (3) The misalignment between existing optimization methods and real-world conditions. Most existing approaches are designed for high-quality inputs or offline settings, and therefore struggle to perform effectively under degraded visual conditions. Moreover, the optimization objectives in compression differ fundamentally from those of standard computer vision tasks. Embodied image compression is tailored for emerging robotic visual systems (RVS) operating under extremely low bit-rate constraints, rather than conventional human- or machine-oriented visual systems (HVS/MVS). 

% To analyze this, we conduct a lightweight preliminary study: We apply varying levels of image/video compression to a mainstream VLA model \cite{vla17vlaadapter} in the LIBERO simulation environment \cite{libero} and evaluate its task success rates across four categories of tasks. As shown in Fig. \ref{previous research}, the results indicate that both standard image compression methods (JPEG) and video compression schemes (H.264/H.265/H.266) exhibit a sharp, cliff-like drop in performance once the compression level exceeds a certain threshold. Notably, the decline in success rate is more pronounced in the Object and Long task categories which rely heavily on fine-grained visual details, such as object boundaries and textures. This poses significant obstacles to the real-world deployment of long-range precision missions.

To address this issue, we propose CR-VLA, a compression adaptation framework designed to improve the robustness of VLA models for remote deployment. In our framework, a Compression Prior Extractor (CPE) and a Compression-Aware Modulation (CAM) layer are respectively proposed to extract low-bandwidth compression priors and reconstruct damaged visual features. The action expert retrieves the compression prior through a dedicated attention branch. In addition, a reconstruction head is introduced at a specific layer of the VLM to implicitly endow the model with compression recovery capability. 
Extensive experiments in both simulation and real-world environments demonstrate that our approach significantly improves the robustness of VLA models under various transmission conditions with fewer task-specific training iterations.
In summary, our main contributions are summarized as follows:

\begin{itemize}
    \item We propose CR-VLA, a compression-robust VLA model with efficient compression adaptation capability, which improves robustness against compression-induced degradation. CR-VLA demonstrates exceptional bandwidth robustness in both simulation and real-world experiments.
    \item We design a CPE to extract low-bandwidth compression prior information, and CAM utilizes this to guide the restoration of damaged visual features. The reconstruction head during training implicitly endows VLM representations with robustness.
    \item We design an action anchor that directly guides stable motion generation under low-bandwidth conditions through a specialized bridging mechanism.
\end{itemize}

\section{Related Work}
\label{sec: related work}

\begin{figure*}[t]
\centering
\includegraphics[width=1.0\textwidth]{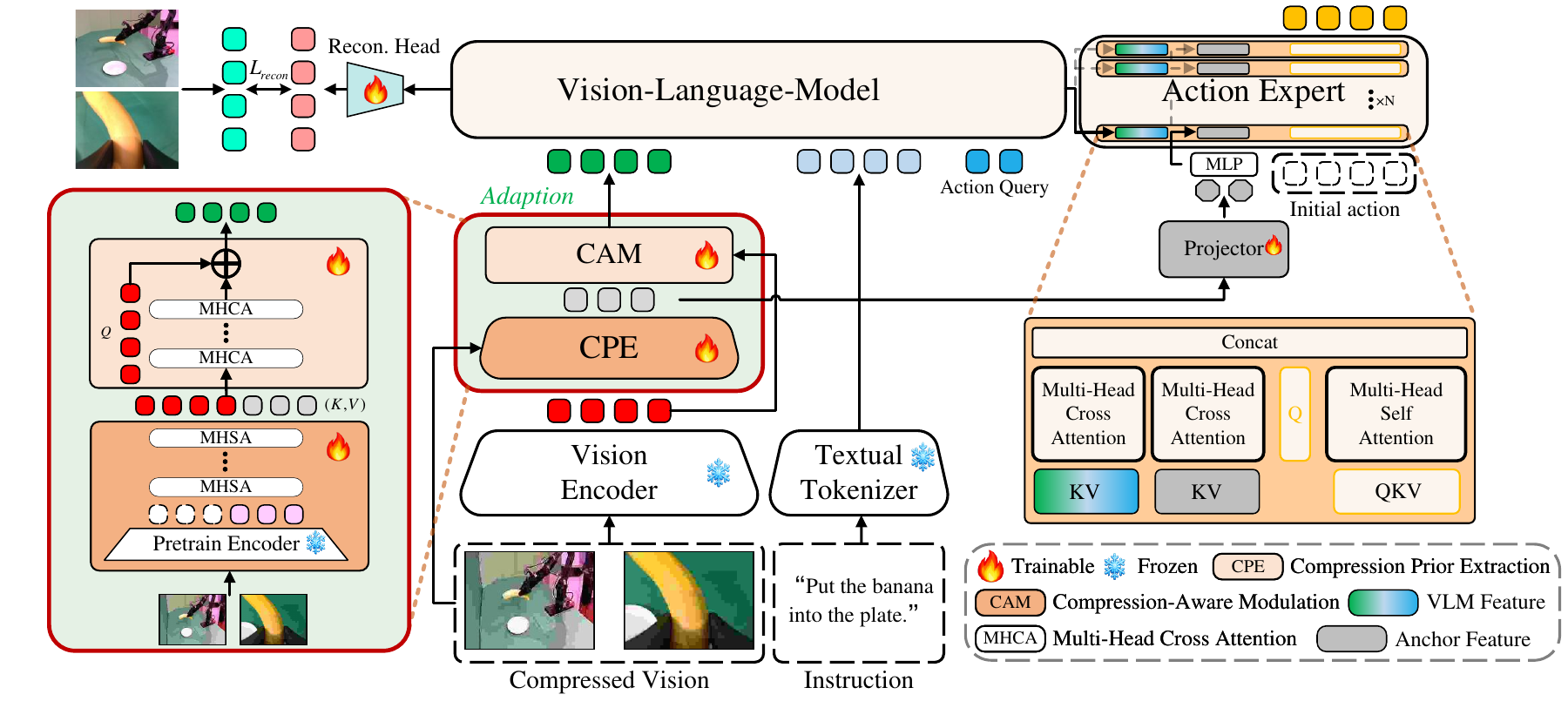}
\vspace{-20pt}
\caption{The overall structure of our proposed CR-VLA method.}
\label{overall}
\vspace{-15pt}
\end{figure*}

\subsection{Vision-Language-Action (VLA) Models}
Building upon the advances of pre-trained Vision-Language Models (VLMs) \cite{vlm1prismatic,vlm2pailigemma2,vlm3visualinstructiontuning,vlm4eagle2}, VLA models \cite{vla1survey,vla2more,vla3graspvla,vla4cogact,vla5pdvla,vla6whatmatters,vla7closedloop,vla8grootn1,vla9rt2,vla10pi0.5,vla11openvlaoft} aim to enable real-world embodied systems to achieve high-level scene reasoning and low-level object manipulation through natural language instructions and visual observations. OpenVLA \cite{vla12openvla} introduces the first open-source VLA model pre-trained on large-scale datasets \cite{vla13oxe}. Dual-system VLA architectures \cite{vla14dualsys1,vla15dualsys2,vla16sualsys3openhelix} have attracted increasing attention, marking an important step toward high-frequency robotic manipulation. Subsequently, a series of works further enhance spatial perception of VLA models by incorporating depth estimation \cite{3d63dvla,3d7spatialvla,3d84dvla}, point cloud \cite{3d4pointvla, 3d3geovla} or spatial projection \cite{3d9bridgevla,3d10cvla}. Although these models significantly improve the performance of VLAs, their reliance on multi-modal visual perception introduces a strong dependency on high-quality visual information. However, they often overlook the inherent conflict between limited bandwidth and strict control frequency requirements in real-world deployment. Empirically \cite{rvs}, images must be compressed to 0.1\% of their original size to meet channel constraints in real-world deployments. As a result, deploying VLAs on physical robotic systems at scale remains highly challenging.

\subsection{Compression Adaptation for Embodied Systems}
Conventional Image/Video Coding for Machines (ICM/VCM) \cite{icm1,icm2,icm3,icm4,icm5} is primarily designed for HVS/MVS and typically operates in an open-loop manner. This paradigm is poorly aligned with embodied VLA systems, which follow a closed-loop cycle of perception, compression, action generation, and state transition \cite{rvs}. In such settings, even mild corruption of task-critical cues can propagate into irreversible control errors. As a result, improvements in rate–distortion performance or recognition accuracy do not necessarily translate into higher manipulation success rates.

Moreover, existing evaluations commonly reuse high-bitrate computer-vision benchmarks such as COCO \cite{coco} and ImageNet \cite{imagenet}, emphasizing classification or detection rather than closed-loop control. Although recent studies explore compression for VLMs \cite{comp4vlm1,comp4vlm2,comp4vlm3,comp4vlm4,comp4vlm5}, they still focus on multimodal understanding and rarely treat real deployed VLA policies as the final benchmark. This reveals a critical gap: there is currently no established approach that designs the VLA itself for robustness under bandwidth-limited, compression-degraded observations. Our work addresses this missing problem. Rather than proposing another compression codec specialized for VLA, we aim to endow the policy model with compression robustness, so that task success can be preserved even when communication bandwidth is constrained.

% \subsection{Visual Feature Supervision for VLAs}
% Model latent representations can be optimized via reconstruction- or alignment-based supervision to improve their adaptability to downstream tasks. For reconstruction-based supervision, HPM \cite{supervision1} introduces an auxiliary reconstruction loss prediction task, thus bootstraps the performance of masked image modeling
% across various downstream tasks. Ross3D \cite{supervision2} incorporates visual pretext tasks as 3D-aware supervision signals to enhance the 3D scene understanding capabilities of VLMs. ROSS \cite{supervision3} reconstructs continuous, appearance-level visual features through denoising, whereas ASVR \cite{supervision4} reconstructs discrete, semantic-level visual indices via autoregression. UP-VLA \cite{supervision5} devises a training paradigm that unifies policy learning with visual prediction and multi-modal understanding which improves the precision and visual generalization of policy. ReconVLA \cite{supervision6} leverages reconstruction within gaze-centered areas to supervise the model, thereby steering VLAs to allocate attention toward target objects. Spatial Forcing \cite{supervision7} guides the intermediate representations of models towards geometry-aware structures, yielding improvements in both training and data efficiency. Despite their strong performance, their effectiveness degrades in practical scenarios when the quality of visual inputs deteriorates, limiting their practicality in real-world deployment.

\section{Methodology}
\label{sec:method}

\subsection{Overall Architecture}
The overall structure of our proposed CR-VLA is depicted in Fig. \ref{overall}. Compression Prior Extractor (CPE) extracts compression priors from the two camera views. It is then leveraged by a Compression-Aware Modulation (CAM) module to guide the reconstruction of degraded visual features. Meanwhile, the reconstruction head for an intermediate VLM implicitly improves compression robustness. Additionally, we introduce action anchors and inject them into each action head via a dedicated bridging mechanism to facilitate stable action generation.

\subsection{Compression-Aware Representation Reconstruction}
Given dual-view observations from the main camera and the gripper camera at time step t, denoted as $\left( x_{t}^{m},x_{t}^{g} \right) $, we first extract visual representations using a shared Vision Transformer (ViT):
\begin{equation}
\mathbf{V}_t=f_{vit}\left( x_{t}^{m},x_{t}^{g} \right) ,\quad \mathbf{V}_t\in \mathbb{R}^{B\times N\times D}.
\end{equation}
Here, $\mathbf{V}_t$ denotes the backbone visual tokens that encode semantic information from both views. In parallel, we extract compression-aware prior using a Compression Prior Extractor (CPE) as shown in Fig. \ref{overall}. 

Given compressed observations from the main and wrist views, we extract compression priors with a pretrained VAE-style encoder post-trained on public real-world dataset DROID \cite{droid} with deployment-oriented channel simulation. A jointly trained expert head decodes channel parameters, encouraging the latent representation to capture compression-specific degradation cues. It will be removed during inference.
The view-specific features are concatenated, projected into the ViT feature space, and augmented with positional embeddings:
\begin{equation}
\begin{aligned}
&\mathbf{\tilde{E}}_t = \phi \left( 
\left[ f_{enc}\left( x_{t}^{m} \right) ; f_{enc}\left( x_{t}^{g} \right) \right] 
\right) + \mathbf{P}, \\
&\phi \left( \mathbf{E} \right) = \text{GELU}\left( \text{LN}\left( \mathbf{E}\mathbf{W}+\mathbf{b} \right) \right).
\end{aligned}
\end{equation}
A set of $K$ learnable queries $\mathbf{Q}_t$ aggregates the degradation information into compact compression-prior tokens:
\begin{equation}
\mathbf{C}_t=\text{LN}\left( \mathbf{CrossAttn}\left( \mathbf{Q}_t,\mathbf{\tilde{E}}_t \right) \right) ,\ \mathbf{C}_t\in \mathbb{R}^{B\times K\times D}.
\end{equation}
To incorporate the compression prior while preserving the original ViT semantics, we construct a joint context and initialize the visual representation as
\begin{equation}
\mathbf{S}_t=\left[ \mathbf{C}_t;\mathbf{V}_t \right] ,\ \mathbf{U}_{t}^{\left( 0 \right)}=\mathbf{V}_t.
\end{equation}
The visual features are progressively refined through $M$ cross-attention blocks:
\begin{equation}
\begin{aligned}
\mathbf{Z}_{t}^{\left( \ell \right)}&=\mathbf{U}_{t}^{\left( \ell -1 \right)}+\mathbf{CrossAttn}\left( \text{LN}\left( \mathbf{U}_{t}^{\left( \ell -1 \right)} \right) ,\text{LN}\left( \mathbf{S}_t \right) \right) , \\
\mathbf{U}_{t}^{\left( \ell \right)}&=\mathbf{Z}_{t}^{\left( \ell \right)}+\text{FFN}\left( \text{LN}\left( \mathbf{Z}_{t}^{\left( \ell \right)} \right) \right) ,\ \ell =1,\cdots ,\boldsymbol{M}
\end{aligned}
\end{equation}
A learnable residual gate controls the contribution of the compression-aware features:
\begin{equation}
\mathbf{Y}_t=\text{LN}\left( \mathbf{V}_t+\sigma \left( \alpha \right) \mathbf{U}_{t}^{\left( \boldsymbol{M} \right)} \right)
\end{equation}
This design allows the model to adaptively recover degraded visual representations without overwriting the original visual semantics.

To improve the compression robustness of intermediate VLM representations, we introduce a lightweight reconstruction head using paired clean and compressed observations. Given the compressed and clean representations $H_{t,comp}^{\left( l \right)}$ and $H_{t,clean}^{\left( l \right)}$ from the same VLM layer, the reconstruction head $R_{\theta} \left( \cdot  \right)$ predicts a residual correction:
\begin{equation}
\hat{H}_{t,clean}^{\left( l \right)}=H_{comp}^{\left( l \right)}+R_{\theta}\left( H_{comp}^{\left( l \right)} \right) .
\end{equation}
We measure feature discrepancy using cosine distance and Smooth L1 loss:
\begin{equation}
\begin{aligned}
D\left( \mathbf{A},\mathbf{B} \right) &=1-\frac{1}{BN}\sum_{b,n}{\cos \left( \mathbf{A}\left[ b,n \right] ,\mathbf{B}\left[ b,n \right] \right)}\\
&+\beta \text{SmoothL}1\left( \mathbf{A},\mathbf{B} \right) .
\end{aligned}
\end{equation}
The training objective is
\begin{equation}
\begin{aligned}
\mathcal{L}_{rec}^{\left( l \right)}&=D\left( \hat{H}_{t,clean}^{\left( l \right)},\text{SG}\left( H_{t,clean}^{\left( l \right)} \right) \right) \\
&+\lambda _{dir}D\left( H_{t,comp}^{\left( l \right)},\text{SG}\left( H_{t,clean}^{\left( l \right)} \right) \right) \\
&+\lambda _{res}\lVert R_{\theta}\left( H_{t,comp}^{\left( l \right)} \right) \rVert _{2}^{2} ,
\end{aligned}
\end{equation}
where \(\mathrm{SG}(\cdot)\) denotes the stop-gradient operator.
The reconstruction head provides auxiliary supervision during training and is removed at inference, introducing no additional deployment overhead.

% where $R_{\theta}$ denotes the reconstruction head.
% We use the cosine distance to constrain the semantic direction
% \begin{equation}
% \mathcal{L}_{cos}=\frac{1}{BN}\sum_{b=1}^B{\sum_{n=1}^N{\left[ 1-\frac{\left< \hat{h}_{b,n},h_{b,n}^{*} \right>}{\lVert \hat{h}_{b,n} \rVert _2\lVert h_{b,n}^{*} \rVert _2+\epsilon} \right]}},
% \end{equation}
% where
% \begin{equation}
% \hat{h}_{b,n}=\hat{H}_{t,clean}^{\left( l \right)}\left[ b,n \right] ,h_{b,n}^{*}=H_{t,clean}^{\left( l \right)}\left[ b,n \right].
% \end{equation}
% And regression loss is used to constrain the feature amplitudes.
% \begin{equation}
% \mathcal{L}_{reg}=\frac{1}{BND}\sum_{b,n,d}{\rho _{\delta}\left( \hat{H}_{b,n,d}-H_{b,n,d}^{*} \right)},
% \end{equation}
% where $\rho _{\delta}$ is the Smooth L1 function. The final reconstruction loss is
% \begin{equation}
% \mathcal{L}_{rec}^{\left( l \right)}=\mathcal{L}_{cos}+\beta \mathcal{L}_{reg}.
% \end{equation}
% The reconstruction head provides auxiliary supervision during training and can be completely removed during inference, thus avoiding additional inference overhead during deployment.

\subsection{Compression-Prior Action Anchoring}

% To enforce task-relevant representations, we introduce a bounding box prediction head to explicitly model object localization
% \begin{equation}
% \hat{\mathbf{B}}_t = f_{\mathrm{bbox}}(\mathbf{H}_t^{(l)}),\hat{\mathbf{B}}_t\in \mathbb{R}^{(M \times 4)}
% \end{equation}
% where with M denotes the number of objects. The bounding box supervision is defined as
% \begin{equation}
% \mathcal{L}_{\mathrm{bbox}} = \mathcal{L}_{\mathrm{reg}}(\hat{\mathbf{B}}_t, \mathbf{B}_t).
% \end{equation}
% Here, $\mathbf{B}_t$ represents the ground-truth bounding boxes, and $\mathcal{L}_{\mathrm{reg}}$ is an IoU-based loss. This supervision promotes spatial awareness and encourages the model to focus on structurally meaningful regions, which are particularly vulnerable to compression artifacts.

Although CAM improves visual representations, compression priors reach the Action Expert only indirectly through the VLM. We therefore introduce Compression-Prior Action Anchoring (CPAA), which allows action queries to directly retrieve degradation cues from CPE.

Let $\mathbf{A}_{t}^{\left( \ell -1 \right)}$, $\mathbf{H}_{t}^{\left( \ell \right)}$ and $\mathbf{C}_t$ denote the action representations, VLM features, and compression-prior tokens, respectively. We first project the prior into the action feature space:
\begin{equation}
\mathbf{\bar{C}}_t=\text{LN}\left( \mathbf{W}_{c2}\text{GELU}\left( \mathbf{W}_{c1}\mathbf{C}_t \right) \right)
\end{equation}
At each Action Expert block, the action representations serve as shared queries to independently retrieve information from action, VLM, and prior features:
\begin{equation}
\begin{aligned}
\mathbf{Q}_{t}^{\left( \ell \right)}&=\mathbf{W}_{q}^{\left( \ell \right)}\text{LN}\left( \mathbf{A}_{t}^{\left( \ell -1 \right)} \right) ,\\
\mathbf{O}_{self}^{\left( \ell \right)}&=\text{MHSA}\left( \mathbf{Q}_{t}^{\left( \ell \right)},\mathbf{A}_{t}^{\left( \ell -1 \right)} \right) ,\\
\mathbf{O}_{\text{vlm}}^{\left( \ell \right)}&=\text{MHCA}\left( \mathbf{Q}_{t}^{\left( \ell \right)},\mathbf{H}_{t}^{\left( \ell \right)} \right) ,\\
\mathbf{O}_{\text{prior}}^{\left( \ell \right)}&=\text{MHCA}\left( \mathbf{Q}_{t}^{\left( \ell \right)},\mathbf{\bar{C}}_t \right) .
\end{aligned}
\end{equation}
The prior response acts as a compression-aware action anchor. A learnable gate adaptively controls its contribution:
\begin{equation}
g_{t}^{\left( \ell \right)}=\tan\text{h}\left( \alpha _{\ell} \right) \cdot \sigma \left( \text{MLP}\left[ \text{Pool}\left( \mathbf{A}_{t}^{\left( \ell -1 \right)} \right) ;\text{Pool}\left( \mathbf{\bar{C}}_t \right) \right] \right) ,
\end{equation}
where $\alpha _{\ell}$ is initialized to zero for stable training. 

\begin{table*}[t]
\centering

\setlength{\tabcolsep}{8pt}  
\renewcommand{\arraystretch}{0.7} %

\begin{tabular}{l|c|ccccc|c}
\toprule
\textbf{Methods}  & \textbf{Clean} & \textbf{High-BW} & \textbf{Medium-BW} & \textbf{Low-BW} & \textbf{Lowest-BW} & \textbf{Fluct.-BW} & \textbf{Robust Avg.} \\
\midrule

\multicolumn{7}{c}{\textbf{LIBERO-Spatial}} \\
\midrule
Baseline             & \textbf{99.2} & \textbf{99.2} & \textbf{98.8} & \textbf{99.2} & 86.8 & 93.4 & 95.5 \\
Baseline-Aug   & 89.2 & 89.6 & 88.4 & 89.2 & 88.4 & 88.6 & 88.8 \\
\textbf{CR-VLA}        & 97.0 & 96.8 & 97.2 & 97.8 & \textbf{97.8} & \textbf{97.7} & \textbf{97.5} \\
%\textbf{Ours}        & 96.6 & 97.8 & 97.0 & 96.6 & 96.4 & 97.0 \\
\midrule

\multicolumn{7}{c}{\textbf{LIBERO-Object}} \\
\midrule
Baseline             & 96.4 & 82.4 & 68.2 & 60.2 & 17.0 & 51.1 & 55.8 \\
Baseline-Aug   & 98.8 & \textbf{99.0} & 97.8 & 97.6 & 98.0 & 97.9 & 98.0 \\
\textbf{CR-VLA}        & 98.8 & \textbf{99.0} & 99.0 & \textbf{99.4} & \textbf{99.0} & \textbf{99.2} & \textbf{99.1} \\
%\textbf{Ours}        & \textbf{99.2} & \textbf{99.0} & \textbf{99.2} & 98.2 & 98.2 & 98.7 \\
\midrule

\multicolumn{7}{c}{\textbf{LIBERO-Goal}} \\
\midrule
Baseline             & \textbf{97.6} & 90.6 & 94.8 & 82.2 & 59.4 & 76.7 & 80.7 \\
Baseline-Aug   & 96.4 & 94.8 & 94.6 & 93.6 & 94.0 & 93.8 & 94.2 \\
\textbf{CR-VLA}        & 96.0 & 95.0 & \textbf{95.6} & \textbf{96.6} & \textbf{95.2} & \textbf{95.9} & \textbf{95.7} \\
%\textbf{Ours}        & 94.6 & \textbf{95.6} & 94.2 & 94.2 & 94.8 & 94.7 \\
\midrule

\multicolumn{7}{c}{\textbf{LIBERO-Long}} \\
\midrule
Baseline             & \textbf{95.0} & \textbf{90.4} & \textbf{89.6} & 84.8 & 42.8 & 73.7 & 76.3 \\
Baseline-Aug   & 78.4 & 75.2 & 76.0 & 76.0 & 74.8 & 75.4 & 75.5 \\
\textbf{CR-VLA}        & 87.6 & 87.0 & 88.8 & \textbf{86.8} & \textbf{87.6} & \textbf{87.6} & \textbf{87.6} \\
%\textbf{Ours}        & 80.8 & 77.4 & 76.8 & 84.0 & 76.0 & 78.6 \\
\bottomrule

\end{tabular}
\caption{Success Rate (\%) on LIBERO benchmarks under different Transmission Bandwidth. \textbf{Bold} means best results.}
\vspace{-10pt}
\label{libero_compression}
\end{table*}
%%%%%%%%%%%%%%%%%%%%  table %%%%%%%%%%%% %%%%%%%%%%

The three attention outputs are concatenated to update the action representations:
\begin{equation}
\begin{aligned}
\mathbf{Z}_{t}^{\left( \ell \right)}&=\mathbf{W}_{o}^{\left( \ell \right)}\left[ \mathbf{O}_{self}^{\left( \ell \right)};\mathbf{O}_{\text{vlm}}^{\left( \ell \right)};g_{t}^{\left( \ell \right)}\mathbf{O}_{\text{prior}}^{\left( \ell \right)} \right] .\\
\mathbf{\tilde{A}}_{t}^{\left( \ell \right)}&=\mathbf{A}_{t}^{\left( \ell -1 \right)}+\mathbf{Z}_{t}^{\left( \ell \right)}, \\
\mathbf{A}_{t}^{\left( \ell \right)}&=\mathbf{\tilde{A}}_{t}^{\left( \ell \right)}+\text{FFN}\left( \text{LN}\left( \mathbf{\tilde{A}}_{t}^{\left( \ell \right)} \right) \right) .
\end{aligned}
\end{equation}
Finally, the refined representations are decoded into continuous actions and optimized using L1 regression:
\begin{equation}
\hat{\text{a}}_{\text{t}}=f_{\text{act}}\left( \mathbf{A}_{t}^{\left( L \right)} \right) ,\mathcal{L}_{\text{act}}=\frac{1}{BT_a}\sum_{b,\tau}{\lVert \hat{\text{a}}_{b,\text{t}+\tau}-\text{a}_{b,\text{t}+\tau} \rVert _1}.
\end{equation} 
This independent attention design prevents the compact compression prior from being overwhelmed by the longer VLM sequence, while the zero-initialized gate preserves the original Action Expert at the beginning of training.

\begin{table*}[t]
\centering

\setlength{\tabcolsep}{16pt}  
\renewcommand{\arraystretch}{0.5} %

\begin{tabular}{l|c|ccccc|c}
\toprule
\textbf{Methods} & \textbf{Iterations} & \textbf{1/5} & \textbf{2/5} & \textbf{3/5} & \textbf{4/5} & \textbf{5/5} & \textbf{Avg. Len} \\
\midrule

\multicolumn{8}{c}{\textbf{Clean}} \\
\midrule
Baseline            & 200000 & \textbf{98.5} & \textbf{95.0} & \textbf{90.5} & \textbf{85.3} & \textbf{80.0} & \textbf{4.500} \\
Baseline-Aug  & 45000  & 94.4 & 86.4 & 77.1 & 68.7 & 58.9 & 3.855 \\
\textbf{CR-VLA}       & 45000 & 95.0 & 89.0 & 81.0 & 72.7 & 64.1 & 4.018 \\
\midrule

\multicolumn{8}{c}{\textbf{High-BW}} \\
\midrule
Baseline             & 200000 & 83.7 & 69.8 & 58.0 & 46.7 & 37.6 & 2.958 \\
Baseline-Aug   & 45000 & 86.1 & 72.7 & 60.0 & 50.6 & 40.8 & 3.102 \\
\textbf{CR-VLA}        & 45000 & \textbf{92.3} & \textbf{82.7} & \textbf{72.5} & \textbf{63.0} & \textbf{51.8} & \textbf{3.623} \\
% w/o CPE\&CAM       & 45000 & 85.7 & 71.0 & 60.4 & 49.9 & 40.9 & 3.079 \\
% w/o Act. Anchor       & 45000 & 86.1 & 74.5 & 62.7 & 51.9 & 43.1 & 3.183 \\
\midrule

\multicolumn{8}{c}{\textbf{Medium-BW}} \\
\midrule
Baseline             & 200000 & 76.1 & 60.7 & 47.6 & 36.6 & 27.3 & 2.483 \\
Baseline-Aug   & 45000 & 78.9 & 61.7 & 47.5 & 36.4 & 26.5 & 2.510 \\
\textbf{CR-VLA}        & 45000 & \textbf{90.9} & \textbf{80.6} & \textbf{69.9} & \textbf{59.9} & \textbf{49.9} & \textbf{3.509} \\
% w/o CPE\&CAM       & 45000 & 84.5 & 70.1 & 57.2 & 45.8 & 35.3 & 2.929 \\
% w/o Act. Anchor       & 45000 & 86.0 & 70.1 & 57.6 & 46.2 & 36.6 & 2.965 \\
\midrule				

\multicolumn{8}{c}{\textbf{Low-BW}} \\
\midrule
Baseline             & 200000 & 69.9 & 45.6 & 31.7 & 19.1 & 11.4 & 1.777 \\
Baseline-Aug   & 45000 & 82.5 & 65.8 & 51.7 & 40.9 & 32.0 & 2.729 \\
\textbf{CR-VLA}        & 45000 & \textbf{91.5} & \textbf{79.2} & \textbf{66.0} & \textbf{55.4} & \textbf{43.1} & \textbf{3.352} \\
% w/o CPE\&CAM      & 45000 & 84.4 & 70.1 & 55.9 & 44.9 & 34.8 & 2.901 \\
% w/o Act. Anchor       & 45000 & 85.6 & 71.0 & 57.4 & 45.4 & 34.8 & 2.942 \\
\midrule

\multicolumn{8}{c}{\textbf{Lowest-BW}} \\
\midrule
Baseline             & 200000 & 37.6 & 14.1 & 3.6 & 1.4 & 0.3 & 0.570 \\
Baseline-Aug   & 45000 & 84.4 & 66.6 & 50.9 & 39.4 & 28.5 & 2.698 \\
\textbf{CR-VLA}        & 45000 & \textbf{89.6} & \textbf{73.9} & \textbf{60.1} & \textbf{48.0} & \textbf{37.1} & \textbf{3.087} \\
% w/o CPE\&CAM       & 45000 & 82.2 & 61.5 & 43.8 & 33.5 & 22.5 & 2.435 \\
% w/o Act. Anchor       & 45000 & 89.4 & 73.1 & 58.0 & 47.2 & 37.6 & 3.053 \\
\bottomrule			

\end{tabular}
\caption{Success Rate (\%) on CALVIN benchmarks under different Transmission Bandwidth. \textbf{Bold} means best results.}
\vspace{-10pt}
\label{calvin_compression}
\end{table*}
%%%%%%%%%%%%%%%%%%%%  table %%%%%%%%%%%% %%%%%%%%%%

%%%%%%%%%%%%%%%%%%%%  table %%%%%%%%%%%% %%%%%%%%%%
\begin{table}[t]
\centering

\setlength{\tabcolsep}{3pt}  
\renewcommand{\arraystretch}{1} %
\begin{tabular}{l|ccccc|c}
\toprule
\textbf{Methods}  & \textbf{1/5} & \textbf{2/5} & \textbf{3/5} & \textbf{4/5} & \textbf{5/5} & \textbf{Avg. Len} \\
\midrule
UniVLA             & 80.2 & 61.8 & 46.5 & 37.0 & 29.5 & 2.550 \\
OpenVLA-OFT        & 81.5 & 64.0 & 48.5 & 38.5 & 29.5 & 2.620 \\
Baseline           & 83.0 & 65.1 & 49.9 & 39.9 & 30.6 & 2.685 \\
\textbf{CR-VLA (Ours)}      & \textbf{92.2} & \textbf{84.4} & \textbf{76.0} & \textbf{66.3} & \textbf{56.9} & \textbf{3.758} \\
\midrule
w/o CPE            & 85.7 & 71.6 & 58.1 & 47.6 & 37.5 & 3.005 \\
w/o CAM            & 86.1 & 70.5 & 56.5 & 46.1 & 36.5 & 2.957 \\
CPE w/o post-train & 88.9 & 77.6 & 65.4 & 54.8 & 44.1 & 3.308 \\
QP/BPP prior          & 84.8 & 69.2 & 56.4 & 46.3 & 36.1 & 2.928 \\
\midrule
w/o Act. Anchor    & 85.8 & 71.6 & 58.8 & 48.9 & 38.7 & 3.038 \\
Joint Cross-Attn.  & 87.6 & 73.8 & 63.1 & 54.7 & 40.4 & 3.196 \\
\midrule
w/o Recon. Head     & 89.4 & 77.8 & 65.9 & 56.0 & 45.3 & 3.344 \\
% w/o Ground. Sv.    & 88.8 & 77.3 & 66.6 & 56.9 & 46.9 & 3.365 \\
\midrule
\end{tabular}
\caption{Ablation study on CALVIN benchmarks under simulated fluctuating channel. \textbf{Bold} means best results.}
\vspace{-20pt}
\label{tab:ablation_study}
\end{table}
%%%%%%%%%%%%%%%%%%%%  table %%%%%%%%%%%% %%%%%%%%%%

\subsection{Progressive Alignment Training}
We adopt a two-stage training strategy. In the first stage, the ViT and VLM are frozen, while CPE and CAM learn to restore degraded visual features without altering clean representations:
\begin{equation}
\mathcal{L}_{S1}=d\left( \mathbf{Y}_{\text{deg}},\text{SG}\left( \mathbf{V}_{\text{clean}} \right) \right) +\lambda _{\text{id}}d\left( \mathbf{Y}_{\text{clean}},\text{SG}\left( \mathbf{V}_{\text{clean}} \right) \right) ,
\end{equation} 
In the second stage, LoRA, the Action Head, and Reconstruction Head are jointly optimized:
\begin{equation}
\mathcal{L}_{S2}=\mathcal{L}_{\text{act}}+\lambda _{\text{rec}}\gamma \mathcal{L}_{\text{rec}}+\lambda _{\text{vit}}\mathcal{L}_{S1},
\end{equation} 
where $\gamma \in \left[ 0,1 \right]$ progressively introduces bandwidth-degraded observations.
We calibrate codec settings to a common target in bits per pixel per frame (BPP), enabling comparisons across codecs at matched compression budgets:

% \begin{equation}
% \mathcal{L}_{\text{act}}=\lVert \hat{\text{a}}-\text{a} \rVert _1,
% \end{equation} 
% \begin{equation}
% \mathcal{L}_{\text{rec}}=d\left( \mathbf{H}_{\text{deg}}^{\left( l \right)}+R_{\theta}\left( \mathbf{H}_{\text{deg}}^{\left( l \right)} \right) ,\text{SG}\left( \mathbf{H}_{clean}^{\left( l \right)} \right) \right) .
% \end{equation} 
% A curriculum coefficient $\gamma \in \left[ 0,1 \right] $ progressively increases the degraded-data ratio and reduces the available bandwidth.

\begin{equation}
\begin{aligned}
&r=\frac{8S}{N_fHW}\,\,,\ p_{deg}\left( \gamma \right) =p_{\max}\gamma ,\\
&\ r\left( \gamma \right) =r_{\max}-\left( r_{\max}-r_{\min} \right) \gamma 
\end{aligned}
\end{equation} 
Here, $S$ is the encoded size and $N_f$, $H$, $W$ denote the number, height, and width of frames.
% where $S$ is the encoded size in bytes and $N_f$, $H$, and $W$ denote the number, height, and width of frames. Codec-specific parameters are calibrated to achieve the same target $r$. The curriculum is defined as
% \begin{equation}
% p_{\text{deg}}\left( \gamma \right) =p_{\max}\gamma ,\ r\left( \gamma \right) =r_{\max}-\left( r_{\max}-r_{\min} \right) \gamma .
% \end{equation} 
% Thus, all codecs are compared under matched bandwidth budgets rather than codec-specific quality factors. The Reconstruction Head is used only during training and removed at inference.

\section{Experiments}
\label{sec:experiments}

\subsection{Implementation Details}
In Stage I, we train CPE and CAM for 25K steps while freezing the ViT, VLM, and action head. The feature restoration and identity-loss weights are set to 1.0 and 0.1, respectively.

In Stage II, LoRA, the action head, and reconstruction head are jointly trained for 20K steps using AdamW with a learning rate of $2\times e^{-4}$. We use a LoRA rank of 64, alpha of 128, zero dropout, a batch size of 8, eight gradient-accumulation steps, and BF16 precision. The reconstruction and restoration loss weights are 0.05 and 0.01, respectively, and the degraded-data ratio is progressively increased to 50\%. Training is conducted on one 48 GB RTX 4090.

\subsection{Simulation Environment}
Simulation Protocol. We evaluate CR-VLA on the four LIBERO suites and the CALVIN ABC\(\rightarrow\)D benchmark under clean inputs, four fixed bandwidth budgets (\(0.50\), \(0.40\), \(0.32\), and \(0.25\) BPP), and a shared fluctuating-bandwidth trace. Codec parameters are calibrated by achieved BPP to ensure comparable communication budgets. We evaluate the released 200K-step baseline checkpoint directly. Baseline-Aug and CR-VLA are trained independently for 45K task-specific steps with the same task data, augmentation schedule, and batch size. CR-VLA also uses a compression encoder post-trained once on DROID and shared across tasks. Thus, the reported 45K iterations represent the complete training budget of the two adapted methods rather than an additional cost on top of the official Baseline. We report task success on LIBERO and five-subtask chain performance on CALVIN.

\subsubsection{LIBERO}
We compare CR-VLA with the baseline \cite{vla17vlaadapter} on clean inputs and five Bandwidth settings. As shown in Table \ref{libero_compression}, our model achieves the highest average success rate across all four task suites, with particularly notable improvements on the challenging long-horizon LIBERO-Long suite. Results on Spatial and Long further show that our model mitigates the degradation in clean-input performance caused by mixed-quality training data.

% We compare the proposed CR-VLA with the baseline methods . Each task was evaluated for five image quality levels and 500 rollouts under different random seeds to ensure reliable results. Table  shows our method achieves the best average success rates across all four task suites, which is attributed to its strong robustness under low-quality inputs. In the most challenging LIBERO-Long setting, our model demonstrates robust long-horizon task execution even under severe compression. Notably, benefiting from mixed training, the performance of baseline model under low-quality was improved to some extent. However, The introduction of degraded images disrupts the parameter distribution, leading to performance deterioration under clean inputs. In contrast, our method effectively leverages mixed-quality data to maintaining model original ability while significantly enhancing the robustness to compression. Furthermore, experimental results show that our model achieve comparable performance with fewer training iterations, indicating improved training efficiency.

\subsubsection{CALVIN}
We evaluate our CR-VLA on the most challenging ABC$\rightarrow$D generalization setting under varying compression quality levels. The CALVIN long-horizon benchmark consists of sequences of five subtasks. To ensure fair comparison, each method is evaluated over 1000 rollouts. We report both the success rate and the average achieved length across all subtasks. As shown in Table \ref{calvin_compression}, CR-VLA achieves the highest five-subtask success rate at each fixed bandwidth. On clean inputs, its five-subtask average length is 4.018, compared with 3.855 for Baseline-Aug.

% \subsection{Component Analysis}
\subsubsection{Result Analysis}
% Experimental results on two simulation benchmarks demonstrate that our model achieves strong compression robustness with particularly notable gains on challenging long-horizon tasks. These improvements stem from proposed CPE and CAM modules, which extract compression prior and guide the restoration of degraded visual features, while simultaneously promoting stable action generation. Notably, we introduce mixed-quality training data to enhance robustness. However, our analysis reveals that this strategy is inherently a double-edged sword: while the inclusion of compressed samples enables the model to learn representations under degraded inputs but also perturbs the original parameter distribution, leading to noticeable performance degradation under clean inputs. In contrast, our method effectively leverages mixed-quality data through the CPE, mitigating the negative impact while retaining its benefits. As a result, CR-VLA significantly improves robustness to compression without compromising the original capability, enabling reliable performance under low-quality inputs.

CR-VLA achieves the best performance under bandwidth disturbances on both simulation benchmarks, demonstrating strong compression robustness, particularly for challenging long-horizon tasks. CPE and CAM suppress compression-induced perturbations and recover task-relevant visual cues, while the reconstruction head aligns degraded intermediate tokens with clean representations to improve feature consistency. Action-head anchoring further preserves the original action knowledge and stabilizes policy adaptation. Although conventional mixed-quality training improves performance on degraded inputs, it shifts the learned distribution and reduces clean-input performance. CR-VLA mitigates this degradation by separating visual restoration from action prediction and constraining policy drift, thereby benefiting from mixed-quality data. Its performance on clean LIBERO-Spatial and LIBERO-Long inputs further confirms its resistance to mixed-data-induced degradation.
% \subsubsection{Training efficiency}
% We further analyze whether our method improves training efficiency under compressed inputs. As shown in Tables \ref{libero_compression} \& \ref{calvin_compression}, we compare our model at different training iterations with the baseline trained under the official training schedule, and report the relationship between task success rate and training progress. The results indicate that proposed CPE significantly accelerates convergence under compressed inputs. Compared to the baseline, our method achieves higher success rates under low-quality inputs with up to 5$\times$ fewer training iterations. We attribute this improvement to the ability of our method to effectively extract informative signals from compressed data, treating them as stable guidance rather than noise. This enables the VLA model to acquire compression robustness more efficiently during training.

\subsection{Ablation Study}
We evaluate compression robustness under fluctuating bandwidth on CALVIN ABC\(\rightarrow\)D, fine-tuning OpenVLA-OFT and UniVLA \cite{vla11openvlaoft,univla} with the same augmentation strategy. CR-VLA performs best in Table~\ref{tab:ablation_study}. CAM and the reconstruction head mitigate compression-induced feature drift, while action anchoring improves long-horizon execution. CPE supplies priors to both CAM and the action expert. Removing it lowers five-subtask success from 56.9\% to 37.5\%. Skipping CPE post-training or replacing its image-conditioned prior with a QP/BPP embedding reduces five-task success from 56.9\% to 44.1\% and 36.1\%, respectively. Joint cross-attention over concatenated VLM and prior tokens achieves 40.4\%, supporting separate prior retrieval for action generation.
\begin{figure}[t]
\centering
\includegraphics[width=0.5\textwidth]{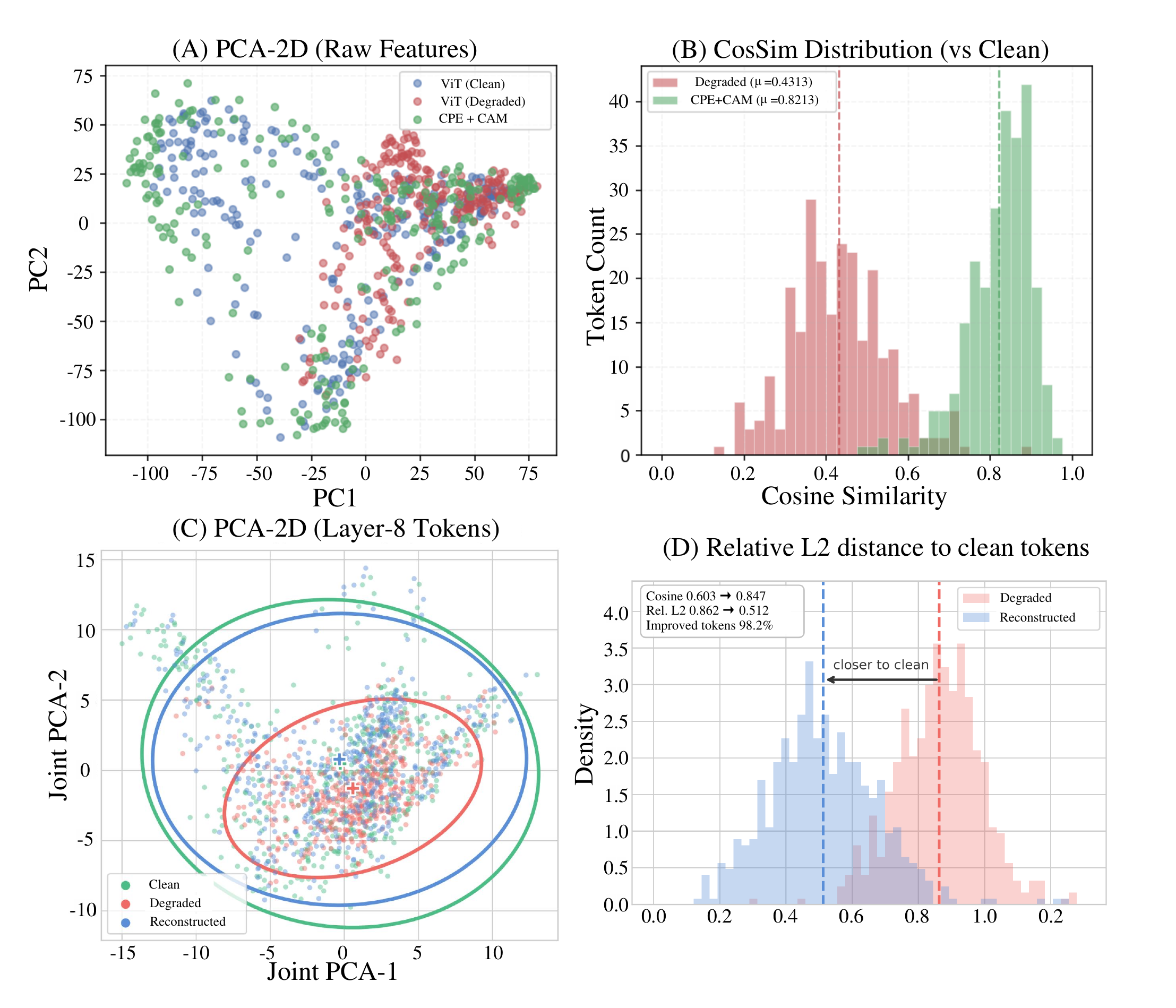}

\caption{Feature alignment at the visual encoder (A–B) and VLM layer 8 (C–D).}
\label{Feature Restoration}
\vspace{-10pt}
\end{figure}

\begin{figure*}[t!]
\centering
\includegraphics[width=1.0\linewidth]{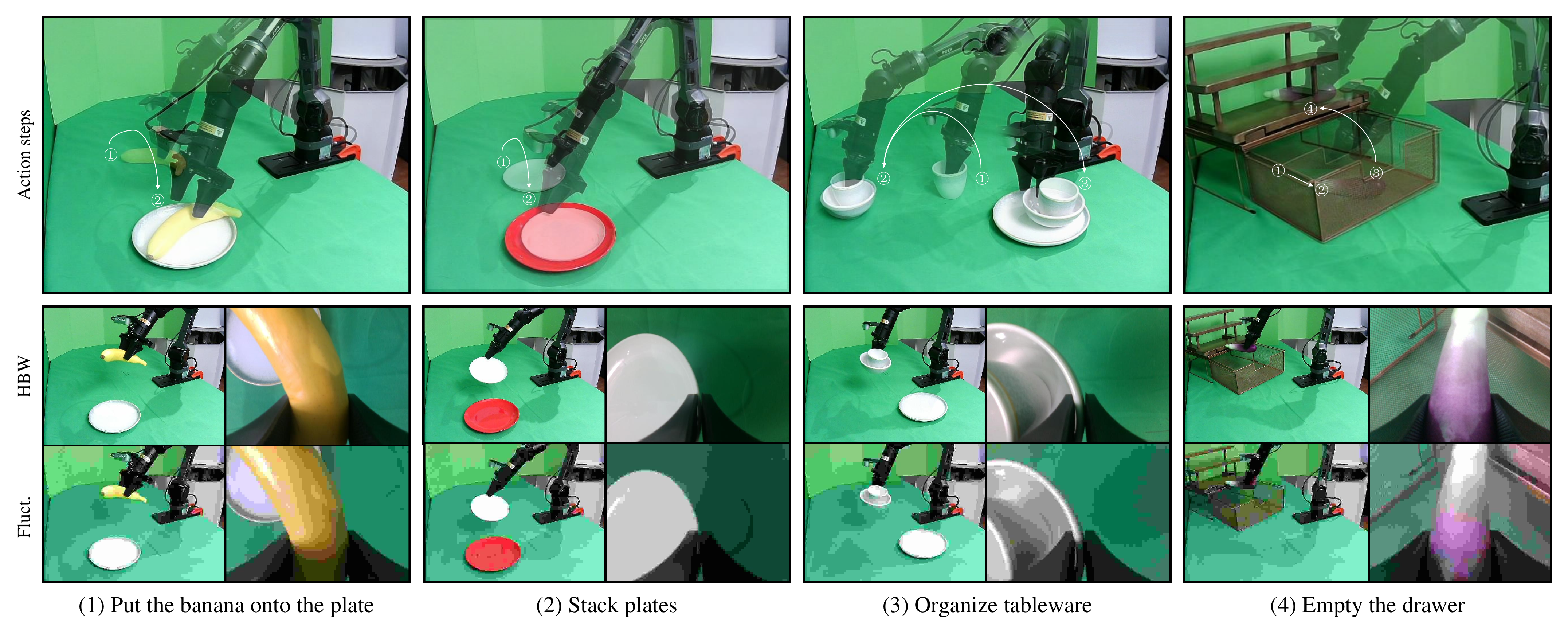}

\caption{Real-world experiment setting and results.}

\label{real-world exp}
\end{figure*}

%%%%%%%%%%%%%%%%%%%%  table %%%%%%%%%%%% %%%%%%%%%%
\begin{table*}[t]
\centering
\setlength{\tabcolsep}{3pt}  
\renewcommand{\arraystretch}{1} %
\begin{tabular}{lccccccc}
\toprule
\textbf{Methods}  & \textbf{Link-cap Trace (Mbps)} & \textbf{Avg. Mbps} & \textbf{P95 Lat. (ms) ↓} & \textbf{Banana ↑} & \textbf{Plates ↑} & \textbf{Tableware ↑} & \textbf{Drawer ↑} \\
\midrule
Base-HBW            & 3.61 fixed & 3.28 & 116 & 85 & 70 & 60 & 45 \\
Base-Aug-HBW        & 3.61 fixed & 3.28 & 116 & 70 & 50 & 40 & 30 \\
CR-HBW              & 3.61 fixed & 3.29 & 124 & 80 & 75 & 55 & 55 \\
\midrule
Base-Fluct          & 1.81-3.61 & 2.38 & 205 & 55 & 35 & 10 & 15 \\
Base-Aug-Fluct      & 1.81-3.61 & 2.38 & 205 & 60 & 40 & 20 & 15 \\
CR-Fluct            & 1.81-3.61 & 2.39 & 214 & \textbf{80} & \textbf{65} & \textbf{60} & \textbf{60} \\
\midrule
\end{tabular}

\caption{Real-world performance under packet-level bandwidth constraints. Uplink rate and latency are measured from packet traces and capture-to-action timestamps, respectively. Success rates are reported over 20 trials per task.}

\label{realworld data}
\end{table*}
%%%%%%%%%%%%%%%%%%%%  table %%%%%%%%%%%% %%%%%%%%%%

We further visualize the experimental results. In Fig.~\ref{Feature Restoration}, (A) and (B) illustrate the restoration effect of CPE \& CAM on degraded visual features. In Fig.~\ref{Feature Restoration} (A), the refined visual tokens overlap more closely with the clean tokens. Mean cosine similarity to the clean features increases from 0.43 to 0.82 (Fig.~\ref{Feature Restoration} (B)), and the corresponding MSE decreases from 14.67 to 8.21. Fig.~\ref{Feature Restoration} (C) shows that training the reconstruction head effectively recovers corrupted internal features. Fig.~\ref{Feature Restoration} (D) indicates that this approach improves the cosine similarity between restored and original features from 0.603 to 0.847, and reduces the relative L2 distance from 0.862 to 0.512. These visualizations demonstrate the effectiveness of both feature reconstruction methods.

% Fig. \ref{Feature Restoration} visualizes the restoration process of degraded visual features by CPE and CAM under an extreme compression scenario. Normalized PCA scatter plots reveal that the restored features significantly realign with the distribution of the original features in terms of orientation, indicating that our method effectively corrects the directional bias introduced by compression. PCA of raw feature space further show that the restored features maintain global structural consistency with the original features. Comparisons of per-token cosine similarity and corresponding histograms demonstrate substantial improvements across nearly all token positions. Our module reduces the MSE from 14.67 to 8.21 and increases CosSim from 0.43 to 0.82, effectively restoring visual token representations close to their original quality in both orientation and structure. Moreover, the results indicate that guidance from the action anchor substantially facilitates the generation of robust actions. This design enables the model to focus on generating high-quality actions even under compression, thereby preventing the action expert from producing aberrant outputs due to corrupted features.

\subsection{Real-World Experiments}
We conducted systematic real-world experiments to validate the compression robustness of our proposed model.

\subsubsection{Experimental Setup}
As shown in Fig. \ref{real-world exp}, we conduct real-world experiments on an AgileX robotic platform equipped with a 6-DoF single arm and a gripper. We deploy all policies in a split robot-server architecture. The robot-side computer only captures and encodes observations from a main camera and a wrist camera at \(640\times480\) and 10 Hz, while all VLA inference is performed on a remote GPU server. The two H.265/RTP streams and returned action commands traverse a transparent dual-NIC Linux gateway, where the robot-to-server traffic is rate-limited at the packet level using Linux Traffic Control. Thus, bandwidth constraints are imposed on the actual communication link rather than by locally compressing observations. For a target bitrate \(b\) in bits per pixel, the encoded payload rate and link capacity are defined as
\begin{equation}
R_{\mathrm{enc}}=bHWfN_{\mathrm{cam}},\qquad
C_{\mathrm{link}}=R_{\mathrm{enc}}/\eta ,
\end{equation}
where \(f=10\) Hz, \(N_{\mathrm{cam}}=2\), and \(\eta=0.85\) reserves bandwidth for transport overhead and control messages. Accordingly, \(b\in\{0.50,0.40,0.32,0.25\}\) corresponds to link capacities of \(\{3.61,2.89,2.31,1.81\}\) Mbps. The high-bandwidth condition uses a fixed 3.61 Mbps link, while the fluctuating condition switches among the four capacities every 5 s using identical prerecorded traces for all methods.
Building upon this setup, we design a suite of tasks spanning multiple levels of complexity, 
%Specifically, the tasks are organized as follows: "Put banana on the plate",“Stack the white plate on the red one” ,"Put the cup into the bowl, then put the bowl onto the plate", and "Open the drawer and put the eggplant on the shelf".
which evaluate the model’s fundamental capability, color discrimination capability, long-horizon task performance, and fine-grained manipulation ability respectively. Base-Aug and CR-VLA use the same 50 demonstrations per task and the same degradation curriculum. We evaluate each policy in 20 trials per task and link condition. Compared with Base-Aug, CR-VLA uses nearly identical uplink throughput and increases P95 capture-to-action latency by 9 ms under the fluctuating trace.

\subsubsection{Result Analysis}
% As shown in Fig. \ref{real-world exp}, CR-VLA matches the baseline high-bandwidth conditions, while remaining substantially more robust under degraded inputs. Under identical packet-level bandwidth traces, CR-VLA incurs only a modest 9-ms increase in P95 loop latency while substantially improving success rates, particularly on long-horizon tasks. Since both models operate at nearly identical wire throughput, the improvement can be attributed to compression-robust representation and action modeling rather than additional communication resources.
% Overall, the results across all tasks demonstrate that CR-VLA exhibits excellent robustness and strong performance under severe bandwidth disturbances while retaining its basic capabilities.
As shown in Fig.~\ref{real-world exp} and Table~\ref{realworld data}, CR-VLA achieves a mean success rate comparable to the baseline under high bandwidth and maintains that level when bandwidth fluctuates. Under the same fluctuating trace, CR-VLA outperforms Base-Aug on all four tasks by an average of 32.5 percentage points, with the largest gains on Tableware and Drawer. These gains come at nearly identical uplink throughput, with only a 9-ms increase in P95 capture-to-action latency.

\section{Conclusion}
% This paper investigates how to enable VLA models to develop strong robustness against compression disturbances by leveraging the compression prior. We conduct lightweight preliminary experiments revealing that existing VLAs suffer from severe visual interference under compression, leading to significant performance degradation.
% To address this issue, we propose CR-VLA, which fully exploits compressed prior to guide visual feature restoration, thereby endowing the model with compression robustness. In addition, the compression prior directly guide the action expert to generate stable actions.
% Extensive simulation results demonstrate that our method effectively extracts informative cues from compressed data to recover degraded visual features, resulting in improved model performance, more stable parameter distributions, and faster convergence. Real-world experiments show the compression robustness of CR-VLA in real deployment scenarios, which further validate its strong practical value.

This paper investigates compression-robust VLA learning for bandwidth-constrained deployment. We show that compression errors propagate from corrupted visual features to shifted VLM representations and unstable actions. CR-VLA addresses these three levels using compression prior-guided modulation for visual restoration, a reconstruction head for clean-target representation alignment, and Compression-Prior Action Anchoring for stable action generation. Extensive simulation experiments demonstrate that CR-VLA consistently improves performance under compression, particularly on challenging long-horizon tasks. Real-world experiments further validate its robustness under practical deployment conditions, highlighting its potential for bandwidth-constrained robotic applications.

\bibliography{aaai2027}


\end{document}